\pdfoutput=1
\documentclass[11pt]{article}
\PassOptionsToPackage{table}{xcolor}
\PassOptionsToPackage{nopatch=footnote}{microtype}
\usepackage[citestyle=authoryear]{colab}
\usepackage{longtable}
\usepackage{tabularx}
\newcolumntype{Y}{>{\centering\arraybackslash}X}
\usepackage{needspace}
\usepackage{placeins}

\definecolor{oursblue}{HTML}{DFECF9}

\labname{ColaLab}
\colabdate{December 2026}
\colabrunningtitle{DexPrism: Decoupling Demonstration Futures into Latent Anticipation and Flow Correction for Dexterous VLAs}

\title{DexPrism: Decoupling Demonstration Futures into Latent Anticipation and Flow Correction for Dexterous VLAs}
\author{\textbf{Zhibo~Zhang}$^{1,2}$, \quad \textbf{Dongming~Han}$^{1}$, \quad \textbf{Changhong~He}$^{2}$, \quad \textbf{Jiahao~Xie}$^{1}$, \quad \textbf{Si~Liu}$^{1}$, \quad \textbf{Huaxia~Xia}$^{2}$, \quad \textbf{Xuetao~Xing}$^{2,\dagger}$}
\institution{$^{1}$Institute of Artificial Intelligence, Beihang University \qquad $^{2}$LinkerBot\\[2pt]{\small $^{\dagger}$Corresponding author: \href{mailto:xuetao@linkerbot.cn}{\texttt{xuetao@linkerbot.cn}}}}

\begin{document}
\maketitle

\begin{colababstract}
Dexterous manipulation requires coordinating arm transport, wrist rotation, and finger articulation through contact, where minor pre-contact errors often cause grasp misses or stalls. Standard vision-language-action (VLA) policies trained with behavior cloning supervise only current actions from current observations, giving the policy no explicit signal about how motions unfold or how contact shifts the required action velocity. We present DexPrism, a training framework that decouples demonstration futures into two complementary supervision paths over a shared dexterity-adapted V-JEPA 2 latent space. First, action-conditioned future-latent alignment supervises training-only query tokens in the vision-language model (VLM) so that its causal features anticipate arm--hand dynamics. Second, multimodal privileged flow distillation evaluates the same flow policy with and without recorded future visual latents and physical object state, and trains a lightweight causal residual adapter to predict the resulting velocity correction. At deployment, all future queries, visual predictors, and privileged inputs are removed, leaving only the residual adapter on top of OpenPI $\pi_{0.5}$ with standard RGB, proprioception, and language inputs. Across 11 DexJoCo tasks, DexPrism raises rand-obj mean success from 52.0\% to 62.6\% (+10.6 pp), outperforming both single-path variants on 10 of 11 tasks while also improving full scene randomization (39.4\%) and multi-task training (52.8\%). Trained separately on two additional hands, DexPrism transfers across embodiments and simulators, raising DexJoCoX LinkerHand L20 success to 33.9\% (+3.9 pp) and VTLA-Bench LinkerHand O6 placement in IsaacSim to 87.5\% (+15.0 pp).

\end{colababstract}

\section{Introduction}
\label{sec:introduction}

\begin{figure*}[t]
    \centering
    \includegraphics[width=\textwidth]{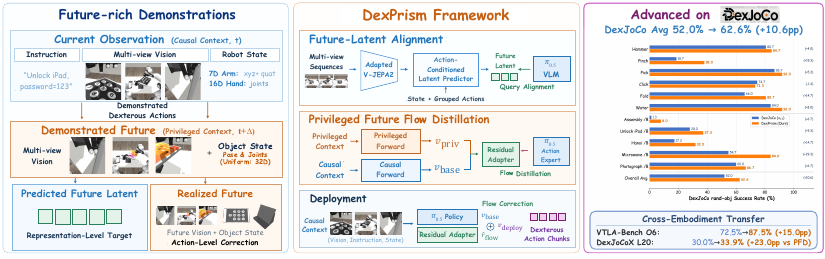}
    \vspace{-6pt}
    \caption{Overview of DexPrism. Action-conditioned future-latent alignment supervises the shared VLM representation, while multimodal privileged flow distillation trains a causal residual adapter. All privileged signals and query tokens are removed at deployment, yielding consistent closed-loop gains across DexJoCo, DexJoCoX (LinkerHand L20), and VTLA-Bench (LinkerHand O6) without inference-time future prediction.}
    \label{fig:overview}
\end{figure*}

Dexterous manipulation requires coordinating arm transport, wrist rotation, and multi-finger articulation through contact~\citep{wang2026dexjoco,xu2026contactgrounded,yuan2026dexac,fu2026decal,fan2023arctic,zhan2024oakink2,bao2023dexart}. Vision-language-action (VLA) policies learn these behaviors from demonstrations through behavior cloning and flow matching~\citep{brohan2023rt2,black2024pi0,physicalintelligence2025pi05,wen2025dexvla,kim2024openvla,cheang2024gr2,bjorck2025gr00t,octo2024,liu2025rdt}. Standard imitation supervises only the current action chunk from current observations, giving the policy no explicit signal about how its motion will unfold or how upcoming contact will move the object. Under partial observability and finger occlusion, small pre-contact errors easily compound into grasp misses, undershoots, or post-grasp stalls.

Recorded demonstrations already contain future frames and, in simulation, future object states. Existing future-supervision methods use only one side of this signal. Representation-alignment methods such as FLARE, FutureVLA, and DexForesight~\citep{zheng2025flare,xu2026futurevla,chen2026dexforesight} align policy features with predicted future embeddings to encourage motion anticipation, without supervising how realized contact outcomes shift the action velocity. Privileged distillation methods such as PFD~\citep{fang2026pfd} distill the denoising velocity shift from future observations into a causal residual, but rely on unaligned policy features to decide when that correction applies. When visual appearance changes sharply across contact or viewpoints, flow distillation alone can drop below the base policy.

We propose DexPrism, which splits demonstration futures into representation-level anticipation and action-level flow correction inside a shared dexterity-adapted V-JEPA 2 latent space (Fig.~\ref{fig:overview}). On the representation side, an action-conditioned predictor forecasts future visual latents from grouped arm, wrist, and finger actions and supervises training-only query tokens in the vision-language model (VLM) to shape its causal features. On the action side, we evaluate the same flow policy with and without recorded future visual latents and physical object state at the same noisy action and flow time, then train a lightweight causal residual adapter to predict the velocity shift from VLM-conditioned action features $\mathbf h_{\rm act}$. Attention masking hides the future queries from the Action Expert, and stop-gradients keep the residual loss on the adapter alone so all training-only components drop out cleanly at deployment.

Across 11 DexJoCo rand-obj tasks, DexPrism raises OpenPI $\pi_{0.5}$ success from 52.0\% to 62.6\% (+10.6 pp). It beats both single-path variants (55.6\% alignment only and 57.5\% flow only) on 10 of 11 tasks and turns the flow-only drop on Photograph~/B (48.0\%) into 66.7\%, ahead of the 60.0\% base policy. This 62.6\% mean is reached without offline scene-depth or 3D hand-mesh reconstruction, compared with 60.5\% reported by DexForesight~\citep{chen2026dexforesight} on GR00T N1.7. Under full scene randomization and multi-task training, DexPrism reaches 39.4\% and 52.8\% versus 34.1\% and 45.5\% for published baselines. Separately trained policies also transfer across hands and simulators, raising DexJoCoX LinkerHand L20 from 30.0\% to 33.9\% (versus 32.0\% for FLARE, 10.9\% for PFD, and 27.9\% for an equal-capacity causal adapter) and VTLA-Bench LinkerHand O6 in IsaacSim from 72.5\% to 87.5\%.

Our contributions are threefold:
\begin{enumerate}
    \item \textbf{Decoupled future supervision for dexterous VLAs.} We split demonstration futures into action-conditioned latent alignment for the VLM and privileged velocity distillation for a causal residual adapter, removing all future modules and privileged inputs at deployment.
    \item \textbf{Multimodal privileged flow distillation.} We pair recorded future visual latents with physical object state to form a lower-variance flow correction target, outperforming single-modality physical (52.1\%) and visual (52.6\%) flow supervision (57.5\% multimodal) on 7 of 11 DexJoCo tasks (matching or exceeding both on 8 of 11).
    \item \textbf{Closed-loop gains across benchmarks and hands.} DexPrism improves DexJoCo rand-obj by +10.6 pp (62.6\%), rand-full by +5.3 pp (39.4\%), and multi-task by +7.3 pp (52.8\%), and transfers to DexJoCoX LinkerHand L20 (+3.9 pp) and VTLA-Bench LinkerHand O6 (+15.0 pp).
\end{enumerate}

\section{Related Work}
\label{sec:related}

\subsection{Dexterous Vision-Language-Action Learning}

DexVLA scales a diffusion action expert across heterogeneous embodiments~\citep{wen2025dexvla}, and XL-VLA learns cross-hand latent actions for transfer across dexterous hands~\citep{jiang2026xlvla}.
Other work models interaction dynamics more directly: Video Prediction Policy learns from predictive visual features~\citep{hu2025vpp}, Contact-Grounded Policy predicts future robot and tactile states~\citep{xu2026contactgrounded}, and recent dexterous world models study action-conditioned dynamics for high-DoF control~\citep{yuan2026dexac,fu2026decal}.
On the action-generation side, diffusion and flow matching have become standard interfaces for continuous high-dimensional control~\citep{chi2023diffusion,black2024pi0}, supported by large-scale multi-embodiment datasets~\citep{oneill2024openx}.
DexPrism links these lines of work by asking how a recorded contact outcome can supervise action generation even when the policy cannot fully anticipate that outcome.

\subsection{Future Prediction for Robot Policies}

SuSIE generates visual subgoals for goal-conditioned control~\citep{black2024susie}, GR-1 jointly predicts future images and actions~\citep{wu2024gr1}, and Seer forecasts visual states to guide inverse dynamics~\citep{tian2025seer}.
In latent space, V-JEPA 2 predicts action-conditioned transitions~\citep{assran2025vjepa2}, FLARE and FutureVLA align policy features with future embeddings~\citep{zheng2025flare,xu2026futurevla}, and InternVLA-A1.5 and JEPA Policy couple action generation with latent foresight~\citep{ma2026internvla15,xu2026jepapolicy}.
In our FLARE implementation, future tokens interact with the Action Expert. DexPrism instead uses masked queries to shape the VLM without giving the expert direct access to those queries.
DexForesight~\citep{chen2026dexforesight} aligns policy queries with predictions from a 3D world model trained on offline scene depth and kinematic hand geometry.
DexPrism forecasts visual latents without offline scene-depth or 3D hand-mesh reconstruction. The same adapted encoder embeds the recorded future frames, but these embeddings serve a different purpose: together with physical state, they reveal how the flow velocity changes when the policy observes the outcome.

\subsection{Privileged Supervision and Distillation}

PFD evaluates a shared policy with and without realized future observations and distills the resulting action-denoising difference into a causal residual~\citep{fang2026pfd}.
Pri4R injects privileged 4D scene geometry into VLA training~\citep{kim2026pri4r}, and related dexterous policies distill other simulator-only cues into deployable controllers~\citep{chen2026ptld}.
In video-language reasoning, Future-OPSD~\citep{sun2026futureopsd} scores student responses under paired and unrelated future clips.
DexPrism separates the future evidence that defines a velocity correction from the causal features used to predict it. Physical and visual outcomes define the privileged velocity, while anticipation shapes the adapter's causal inputs.

\section{Method}
\label{sec:method}

\begin{figure*}[t]
    \centering
    \includegraphics[width=\textwidth]{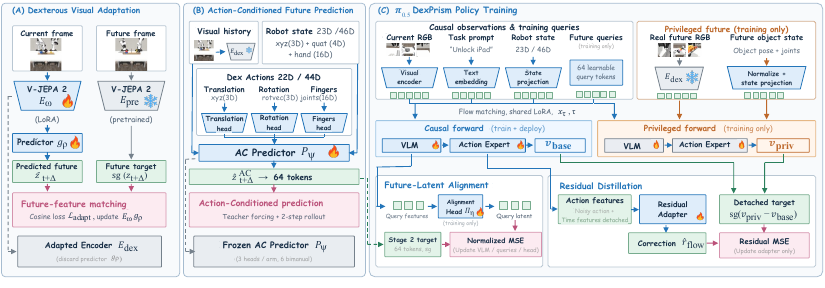}
    \vspace{-6pt}
    \caption{DexPrism training architecture. Left: a V-JEPA 2 encoder is adapted to dexterous trajectories and paired with an action-conditioned predictor producing a 64-token future-latent target. Right: future-latent alignment supervises training-only VLM query tokens, while paired causal and privileged forwards define the flow correction distilled into the residual adapter. All privileged inputs and query tokens are dropped at deployment.}
    \label{fig:method_detail}
\end{figure*}

DexPrism augments a flow-matching VLA policy with two complementary training-only supervision paths built over a shared dexterity-adapted visual latent space $E_{\rm dex}$ (Fig.~\ref{fig:method_detail}). Below, we formalize the base policy and privileged signals (Sec.~\ref{sec:problem}), describe the two-stage future-latent encoder and action-conditioned predictor (Sec.~\ref{sec:future_prediction}), present multimodal privileged flow distillation (Sec.~\ref{sec:distill}) and future-latent alignment (Sec.~\ref{sec:alignment}), and summarize joint optimization and deployment (Sec.~\ref{sec:training}).

The two paths operate at distinct levels of the policy. Path~1 aligns masked VLM query tokens with action-conditioned future latents so that shared VLM weights produce anticipation-aware causal features $\mathbf h_{\rm act}$, while hiding those queries from both causal tokens and the Action Expert. Path~2 evaluates the same flow policy with and without recorded future visual latents and physical state at a shared noisy action and flow time, and trains a zero-initialized causal residual adapter on $\mathbf h_{\rm act}$ with stop-gradients confining the residual loss to the adapter. At inference, only this lightweight adapter remains on top of the base policy.

\subsection{Problem Formulation}
\label{sec:problem}

At control step $t$, the policy receives $\mathbf o_t=(\mathcal I_t,\ell,\mathbf s_t^{\rm rob})$, consisting of synchronized RGB views $\mathcal I_t$, a language instruction $\ell$, and deployment-available robot state $\mathbf s_t^{\rm rob}$, and predicts an action chunk $\mathbf A_t=[\mathbf a_t,\ldots,\mathbf a_{t+H-1}]$.
We build on OpenPI $\pi_{0.5}$~\citep{physicalintelligence2025pi05}, which generates continuous action chunks via flow matching~\citep{lipman2023flowmatching}: for flow time $\tau\in[0,1]$, the noisy action is $\mathbf x_\tau=(1-\tau)\mathbf A_t+\tau\boldsymbol\epsilon$ with $\boldsymbol\epsilon\sim\mathcal N(0,I)$, and the causal policy predicts the velocity $\mathbf v_\theta(\mathbf x_\tau,\tau\mid\mathbf o_t)$.

During training, the same trajectory also supplies future RGB frames and, in simulation, task-relevant object state $\mathbf s_{t+\Delta}^{\rm obj}$ at offset $t+\Delta$. We encode these signals into physical and visual future-context tokens to form the privileged future context for action-level distillation. The deployed policy keeps the exact $\pi_{0.5}$ observation interface: no future frames, no object-state estimators, and no additional cameras.

\subsection{Dexterous Action-Conditioned Future-Latent Prediction}
\label{sec:future_prediction}

Pretrained video encoders such as V-JEPA 2 capture general motion statistics, but dexterous manipulation depends on fine contact geometry and hand--object configurations that rarely appear in web video. Generic video latents also lack an interface for high-dimensional arm--hand actions. We adapt the encoder to dexterous trajectories and train an action-conditioned predictor in two stages. The resulting latent space provides both the alignment target for the VLM and the visual stream of the privileged future context.

\paragraph{Stage 1: visual adaptation.}
Starting from the pretrained V-JEPA 2 encoder $E_{\rm pre}$~\citep{assran2025vjepa2}, we adapt it to dexterous trajectories with LoRA to obtain $E_\omega$. For readability we omit the camera-view superscript, as the same procedure runs independently per view (Appendix~\ref{app:implementation}). Given the current frame, a lightweight predictor $g_\rho$ maps its adapted embedding toward the frozen pretrained embedding of the future frame at $t+\Delta$ (where $\operatorname{sg}$ denotes stop-gradient):
\begin{equation}
    \mathcal L_{\rm adapt}
    =1-\cos\!\left(
        g_\rho(E_\omega(I_t)),
        \operatorname{sg}(E_{\rm pre}(I_{t+\Delta}))
    \right).
    \label{eq:adapt}
\end{equation}
After adaptation, $g_\rho$ is discarded and the adapted encoder is frozen as $E_{\rm dex}$.

\paragraph{Stage 2: action-conditioned future-latent prediction.}
On top of the frozen $E_{\rm dex}$, an action-conditioned predictor takes a short history of visual latents, robot state, and demonstrated actions and forecasts future latents in the same $E_{\rm dex}$ space. Because arm transport, wrist rotation, and finger articulation operate at distinct spatial scales, we encode them as separate conditioning groups before merging them into the action condition (and apply the same grouping independently to each side for bimanual tasks). Training combines teacher-forced prediction with a short autoregressive rollout:
\begin{equation}
    \mathcal L_{\rm AC}
    =\mathcal L_{\text{teacher-forcing}}
    +\mathcal L_{\text{rollout}}.
    \label{eq:ac_loss}
\end{equation}
The predictor output $\widehat{\mathbf z}_{t+\Delta}^{\rm AC}$ provides the future target for VLM alignment (Sec.~\ref{sec:alignment}), while the frozen encoder $E_{\rm dex}$ encodes the realized future frame as the visual future context for privileged flow distillation (Sec.~\ref{sec:distill}).

\subsection{Privileged Future Flow Distillation}
\label{sec:distill}

\paragraph{Privileged future context.}
Path~2 evaluates the same flow policy twice, sharing all weights, the noisy action $\mathbf x_\tau$, and flow time $\tau$. The base pass sees only the causal observation $\mathbf o_t$. The privileged pass also receives tokens $\mathbf c_t^{\rm priv}$ describing the trajectory at $t+\Delta$. Physical tokens encode simulator object pose and articulation state, exposing geometry that may be occluded. Visual tokens encode recorded future RGB frames from the policy cameras with $E_{\rm dex}$, retaining scene context absent from pose vectors.

Evaluating both passes at the same flow state gives
\begin{equation}
    \mathbf v_{\rm base}
    =\mathbf v_\theta(\mathbf x_\tau,\tau\mid\mathbf o_t),
    \qquad
    \mathbf v_{\rm priv}
    =\mathbf v_\theta(\mathbf x_\tau,\tau\mid\mathbf o_t,\mathbf c_t^{\rm priv}),
    \label{eq:paired_flow}
\end{equation}
and the paired velocity difference isolates the local shift induced by knowing the future outcome:
\begin{equation}
    \mathbf r_{\rm flow}
    =\operatorname{sg}\!\left(\mathbf v_{\rm priv}-\mathbf v_{\rm base}\right).
    \label{eq:flow_residual}
\end{equation}

\paragraph{Residual adapter.}
A lightweight residual adapter $f_\phi^{\rm res}$ regresses $\mathbf r_{\rm flow}$ on the causal action features $\mathbf h_{\rm act}$, noisy action $\mathbf x_\tau$, and flow-time embedding $\mathbf e_\tau$. Its output layer is zero-initialized so optimization starts from the exact base policy:
\begin{equation}
    \mathcal L_{\rm res}
    =\left\|
        f_\phi^{\rm res}\!\left(
            \operatorname{sg}(\mathbf h_{\rm act}),
            \mathbf x_\tau,
            \operatorname{sg}(\mathbf e_\tau)
        \right)
        -\mathbf r_{\rm flow}
    \right\|_2^2.
    \label{eq:residual_loss}
\end{equation}

\Needspace{7\baselineskip}
\paragraph{Remark (Conditional-Variance Analysis of Privileged Residual Correction).}
Let $C=(\mathbf x_\tau,\tau,\mathbf o_t)$, $P=(C,\mathbf c_t^{\rm priv})$, and $\mathbf u=\boldsymbol\epsilon-\mathbf A_t$ be the causal inputs, privileged inputs, and sampled velocity, respectively. With infinite data and capacity, squared-error flow matching yields conditional means. By the tower property,
\[
    \mathbb E[\mathbf v^*(P)\mid C]
    =\mathbb E[\mathbb E[\mathbf u\mid P]\mid C]
    =\mathbb E[\mathbf u\mid C]=\mathbf v^*(C).
\]
The population residual thus has zero conditional mean, even when individual paired velocities differ. If only the privileged teacher is optimal, the mean residual given $C$ is the fitted base's systematic error $\mathbf v^*(C)-\mathbf v_{\rm base}$.

\emph{Paired supervision.} Matching $(\mathbf x_\tau,\tau)$ can cancel fluctuations common to both passes, a control-variate effect. By the law of total variance, replacing the single-sample target $\mathbf u-\mathbf v_{\rm base}$ with $\mathbf v^*(P)-\mathbf v_{\rm base}$ reduces conditional variance by $\mathbb E[\operatorname{Var}(\mathbf u\mid P)\mid C]$ componentwise. The reduction is strict wherever velocity remains noisy given $P$. With finite demonstrations, the privileged branch can approximate this smoother target using physical state and future visual evidence of occluded contacts.

\emph{Causal conditioning.} Path~1 shapes the VLM features that condition $\mathbf h_{\rm act}$. The adapter can use these cues to correct phase-dependent errors that an unaligned expert underfits, without reading future queries.

\emph{Optimization.} The auxiliary privileged flow loss regularizes the shared Action Expert's velocity field. Zero initialization preserves the pretrained flow at the outset, and stop-gradients confine $\mathcal L_{\rm res}$ to the adapter. Table~\ref{tab:main_objectives} measures privileged regularization and residual distillation jointly.

\subsection{Future-Latent Alignment}
\label{sec:alignment}

To inject predictive dynamics into the VLM backbone without altering its deployment interface, we append $N_q$ learnable future-query tokens to the VLM prefix during training. These tokens attend to the causal VLM context to read out a future-predictive representation, while attention masking prevents both causal observation tokens and the Action Expert from attending to the query positions. Because nothing downstream depends on them directly, the queries can be dropped cleanly at inference.

After passing through the shared VLM, the query hidden states $\mathbf h_Q$ are projected into the adapted V-JEPA 2 space by an alignment head $\Pi_\eta$, and the predicted future latent is mapped to the same token layout as $\widetilde{\mathbf z}_{t+\Delta}^{\rm AC}$. Normalizing each token vector aligns token direction independently of channel scale:
\begin{equation}
    \mathcal L_{\rm align}
    =\frac{1}{N_q}\sum_{i=1}^{N_q}
    \left\|
        \nu\!\left(\Pi_\eta(\mathbf h_{Q,i})\right)
        -\operatorname{sg}\!\left(\nu(\widetilde{\mathbf z}_{t+\Delta,i}^{\rm AC})\right)
    \right\|_2^2,
    \qquad
    \nu(\mathbf z)=\frac{\mathbf z}{\|\mathbf z\|_2}.
    \label{eq:align_loss}
\end{equation}
The alignment loss updates only the query embeddings, alignment head, and shared VLM parameters. It shapes action generation indirectly through the causal VLM features that condition the Action Expert.

\subsection{Training Objective and Inference}
\label{sec:training}

We freeze the adapted encoder and action-conditioned predictor during policy optimization and minimize
\begin{equation}
    \mathcal L_{\rm total}
    =\underbrace{\mathcal L_{\rm FM}^{\rm base}
    +\lambda_{\rm res}\mathcal L_{\rm res}
    +\lambda_{\rm priv}\mathcal L_{\rm FM}^{\rm priv}}_{\text{action level}}
    +\underbrace{\lambda_{\rm align}\mathcal L_{\rm align}}_{\text{representation level}},
    \label{eq:total_loss}
\end{equation}
where $\mathcal L_{\rm FM}^{\rm base}$ and $\mathcal L_{\rm FM}^{\rm priv}$ supervise the shared policy on the causal and privileged passes, respectively. Appendix~\ref{app:implementation} gives the loss weights and gradient routes.

At inference we remove the 64 future-query tokens, alignment head, adapted V-JEPA 2 encoder, action-conditioned predictor, and all privileged tokens and projections. Only the lightweight causal adapter adds parameters to $\pi_{0.5}$. At each Euler step, the policy uses $\mathbf v_{\rm base}+\Delta\mathbf v_\phi$, where $\Delta\mathbf v_\phi$ is the output of $f_\phi^{\rm res}$ in Eq.~\eqref{eq:residual_loss}.

\section{Experiments}
\label{sec:experiments}
\label{sec:exp_setup}

We evaluate how the two paths affect closed-loop control, compare against future-supervision baselines, and test portability across hands and simulators.

\paragraph{Setup and protocol.}
On DexJoCo~\citep{wang2026dexjoco}, we evaluate all 11 tasks (six single-arm, five bimanual) under object/height randomization (rand-obj), full scene randomization (rand-full), and multi-task training (multi-task) with lookahead $\Delta=15$ frames (0.5 s at 30 Hz), reporting mean $\pm$ sample SD over three 50-episode seeds (150 rollouts; implementation details in Appendix~\ref{app:implementation}). All compared policies share the same OpenPI $\pi_{0.5}$ backbone, training schedule, and evaluation protocol within each benchmark group (rand-obj, L20, and O6; Appendices~\ref{app:linker_details} and~\ref{app:o6}), while Table~\ref{tab:main}(A) cites published DexJoCo baselines for rand-full (34.1\%) and multi-task (45.5\%) alongside our reproduced rand-obj Base (52.0\% vs.\ 52.5\% published).

\begin{table}[!t]
\centering
\caption{Closed-loop evaluation across 11 DexJoCo tasks (A), DexJoCoX LinkerHand L20 (B), and VTLA-Bench LinkerHand O6 (C). Base is reproduced for rand-obj, L20, and O6, and cited from published DexJoCo results for rand-full and multi-task; per-protocol details are in Appendices~\ref{app:eval} and~\ref{app:o6}.}
\label{tab:main}
\begingroup\footnotesize\setlength{\tabcolsep}{3pt}\renewcommand{\arraystretch}{1.05}
\begin{tabularx}{\textwidth}{lYYYYYY}
\toprule
\multicolumn{7}{@{}l}{\textbf{(A) Primary Benchmark: DexJoCo 11-Task Suite}}\\
 & \multicolumn{2}{c}{rand-obj} & \multicolumn{2}{c}{rand-full} & \multicolumn{2}{c}{multi-task}\\
\cmidrule(lr){2-3}\cmidrule(lr){4-5}\cmidrule(l){6-7}
Task & Base ($\pi_{0.5}$) & DexPrism & Base ($\pi_{0.5}$) & DexPrism & Base ($\pi_{0.5}$) & DexPrism\\
\midrule
\multicolumn{7}{@{}l}{\textit{Single-arm}}\\
Hammer Nail & 80.7$\pm$7.6 & \textbf{84.7$\pm$4.2} & 17.3$\pm$5.0 & \textbf{28.0$\pm$4.0} & \textbf{86.7$\pm$3.1} & 80.7$\pm$1.2\\
Pinch Tongs & 18.7$\pm$5.0 & \textbf{38.0$\pm$5.3} & 18.7$\pm$1.2 & \textbf{23.3$\pm$6.1} & \textbf{45.3$\pm$6.1} & 43.3$\pm$9.0\\
Pick Bucket & 86.7$\pm$3.1 & \textbf{92.0$\pm$5.3} & \textbf{78.7$\pm$6.1} & 72.7$\pm$4.2 & 83.3$\pm$8.1 & \textbf{89.3$\pm$5.0}\\
Click Mouse & \textbf{74.7$\pm$3.1} & 73.3$\pm$1.2 & 54.7$\pm$7.0 & \textbf{68.7$\pm$7.6} & \textbf{80.7$\pm$3.1} & 58.0$\pm$4.0\\
Fold Glasses & 66.0$\pm$2.0 & \textbf{80.7$\pm$10.3} & 39.3$\pm$3.1 & \textbf{46.0$\pm$6.0} & 42.0$\pm$6.0 & \textbf{64.7$\pm$3.1}\\
Water Plant & 84.0$\pm$5.3 & \textbf{92.0$\pm$2.0} & 75.3$\pm$6.4 & \textbf{80.0$\pm$5.3} & 84.0$\pm$4.0 & \textbf{97.3$\pm$1.2}\\
\midrule
\multicolumn{7}{@{}l}{\textit{Bimanual}}\\
Assembly /B & 1.3$\pm$1.2 & \textbf{8.0$\pm$2.0} & 0.0$\pm$0.0 & \textbf{2.0$\pm$0.0} & 3.3$\pm$2.3 & \textbf{6.0$\pm$3.5}\\
Unlock iPad /B & 28.0$\pm$7.2 & \textbf{37.3$\pm$3.1} & 0.0$\pm$0.0 & \textbf{21.3$\pm$5.0} & 0.7$\pm$1.2 & \textbf{16.0$\pm$7.2}\\
Hanoi /B & 17.3$\pm$6.4 & \textbf{32.0$\pm$4.0} & \textbf{15.3$\pm$2.3} & 11.3$\pm$5.8 & 6.0$\pm$0.0 & \textbf{23.3$\pm$5.8}\\
Microwave /B & 54.7$\pm$4.2 & \textbf{84.0$\pm$5.3} & 54.7$\pm$6.1 & \textbf{56.0$\pm$5.3} & 39.3$\pm$13.0 & \textbf{56.0$\pm$4.0}\\
Photograph /B & 60.0$\pm$9.2 & \textbf{66.7$\pm$5.0} & 21.3$\pm$2.3 & \textbf{24.0$\pm$5.3} & 29.3$\pm$1.2 & \textbf{46.0$\pm$4.0}\\
\midrule
\rowcolor{oursblue}
\textbf{11-task mean} & 52.0$\pm$0.7 & \textbf{62.6$\pm$1.5} & 34.1$\pm$2.9 & \textbf{39.4$\pm$1.6} & 45.5$\pm$1.5 & \textbf{52.8$\pm$1.5}\\
\bottomrule
\end{tabularx}

\vspace{5pt}
\begin{tabularx}{\textwidth}{lYYY}
\toprule
\multicolumn{4}{@{}l}{\textbf{(B) Cross-Embodiment Validation: DexJoCoX (LinkerHand L20)}}\\
Task & Base ($\pi_{0.5}$) & DexPrism & $\Delta$\\
\midrule
Hammer Nail & 5.3$\pm$2.3 & \textbf{12.0$\pm$6.0} & +6.7\\
Single-Hand Hanoi & 8.0$\pm$3.5 & \textbf{16.0$\pm$3.5} & +8.0\\
Pick Bucket & \textbf{74.0$\pm$5.3} & 60.0$\pm$2.0 & $-$14.0\\
Microwave /B & 62.7$\pm$3.1 & \textbf{66.7$\pm$4.6} & +4.0\\
Unlock iPad /B & 28.0$\pm$3.5 & \textbf{36.0$\pm$10.0} & +8.0\\
Photograph /B & 2.0$\pm$2.0 & \textbf{12.7$\pm$3.1} & +10.7\\
\midrule
\rowcolor{oursblue}
\textbf{L20 6-task mean} & 30.0$\pm$2.4 & \textbf{33.9$\pm$1.4} & \textbf{+3.9}\\
\bottomrule
\end{tabularx}

\vspace{5pt}
\begin{tabularx}{\textwidth}{lYYY}
\toprule
\multicolumn{4}{@{}l}{\textbf{(C) Cross-Simulator Validation: VTLA-Bench (LinkerHand O6)}}\\
Task (Metric) & Base ($\pi_{0.5}$) & DexPrism & $\Delta$\\
\midrule
Ball-to-Box Placement (Success \%) & 72.5$\pm$7.1 & \textbf{87.5$\pm$5.3} & \textbf{+15.0}\\
Soft Paper-Cup Stacking /B (Score 0--100) & --- & \textbf{94.6$\pm$1.4} & ---\\
\bottomrule
\end{tabularx}
\endgroup
\end{table}

\subsection{Closed-Loop Performance and Method Portability}
\label{sec:main_results}

\paragraph{DexJoCo across three evaluation settings.}
DexPrism raises rand-obj mean success from 52.0\% to 62.6\% across 10 of 11 tasks (Table~\ref{tab:main}(A)). The largest improvements occur in contact-sensitive single-arm tool use (Pinch Tongs, Fold Glasses, Water Plant) and multi-stage bimanual coordination (Microwave~/B, Hanoi~/B), where minor pre-contact errors otherwise cause stalls or misaligned handoffs. Under full scene randomization (rand-full) and joint multi-task training, DexPrism reaches 39.4\% and 52.8\% relative to the published DexJoCo references (34.1\% and 45.5\%), improving 27 of 33 task-setting entries overall. In the multi-task regime, gains are concentrated in bimanual tasks whose five-task mean nearly doubles from 15.7\% to 29.5\% (Table~\ref{tab:main}(A)), while Click Mouse remains the main regression where single-finger actuation trades off against shared multi-task capacity.

\paragraph{Comparison with published foresight results.}
On DexJoCo rand-obj, DexPrism reaches 62.6\% over $\pi_{0.5}$ (52.0\%), versus 60.5\% over GR00T N1.7 (49.4\%) in DexForesight~\citep{chen2026dexforesight} (Appendix Table~\ref{tab:published_references}). Because backbones and trial budgets differ (150 vs.\ 100 trials/task), this provides a cross-system reference rather than a controlled comparison; DexPrism reaches this level from 2D RGB and training-only simulator state without offline depth, 3D hand-mesh reconstruction, or inference-time future generation.

\paragraph{Cross-embodiment and cross-simulator transfer.}
Table~\ref{tab:main}(B--C) tests whether the same training recipe transfers to new hands and simulators by training separate L20 and O6 policies with frozen V-JEPA 2.1 current/future-pair embeddings as visual targets (Appendices~\ref{app:linker_details} and~\ref{app:o6}).

On DexJoCoX~\citep{jiang2026dexjocox} with the 20-DoF LinkerHand L20, per-task LoRA policies are trained on the 50 official demonstrations per task using 80-D future proprioception in place of simulator object state. DexPrism improves 5 of 6 tasks and raises the six-task mean from 30.0\% to 33.9\%, with the largest gains on precision finger placement and bimanual tasks; Pick Bucket is the sole exception, where coarse handle grasping relies less on fine contact anticipation.

In IsaacSim, we evaluate two VTLA-Bench~\citep{linkerbot2026vtlabench} tasks with LinkerHand O6 using future simulator object state: single-arm ball-to-box placement and bimanual soft paper-cup stacking (Table~\ref{tab:main}(C) and Table~\ref{tab:main_objectives}(B); protocol details in Appendix~\ref{app:o6}). On ball-to-box placement, DexPrism raises closed-loop success from 72.5\% to 87.5\%, matching Flow Only and outperforming Alignment Only (75.0\%) with no interference between the two paths (Fig.~\ref{fig:o6_results}). On bimanual soft paper-cup stacking with deformable cup physics (evaluated under a shared reference-regularized controller; Appendix~\ref{app:o6_s6}), single-path and single-modality policies (12.58--20.34 mm) suffer wall or multi-region crushes, whereas DexPrism keeps peak deformation within 12.06 mm and leads all four ablations (82.7--92.6) at 94.6 (Fig.~\ref{fig:o6_cup_stacking}).

\subsection{Comparison with Future-Supervision Baselines}
\label{sec:comparisons}

To separate architectural capacity from future supervision on DexJoCoX LinkerHand L20, Causal Adapter attaches the identical residual module to $\pi_{0.5}$ without future targets. It drops below Base (27.9\% vs.\ 30.0\%, Table~\ref{tab:dexjoco_baselines_body}), showing that extra adapter capacity alone does not account for DexPrism's gains. Table~\ref{tab:dexjoco_baselines_body} further compares matched-backbone implementations of FLARE~\citep{zheng2025flare} and PFD~\citep{fang2026pfd} on this six-task L20 suite (implementation details in Appendix~\ref{app:completed_results}). On this 20-DoF hand, PFD degrades sharply (10.9\%) because privileged distillation without anticipatory representation shaping destabilizes residual prediction, while Align Only remains near Base (30.2\%, Appendix~\ref{app:linker_details}). Within this L20 comparison, DexPrism (33.9\%) edges out FLARE (32.0\%) overall and leads or ties on 4 of 6 tasks, showing its clearest advantage on precision keypressing in Unlock iPad~/B while FLARE fares better on Pick Bucket and Photograph~/B.

\begin{table}[!t]
\centering
\caption{Controlled comparison with capacity-matched Causal Adapter, PFD, and FLARE on the same OpenPI $\pi_{0.5}$ backbone on DexJoCoX LinkerHand L20 (closed-loop success \%, mean $\pm$ sample SD over three 50-episode evaluation seeds).}
\label{tab:dexjoco_baselines_body}
\begingroup\small\setlength{\tabcolsep}{3.5pt}
\begin{tabularx}{\textwidth}{lYYYYY}
\toprule
Task & Base ($\pi_{0.5}$) & Causal Adapter & PFD & FLARE & DexPrism\\
\midrule
Hammer Nail & 5.3$\pm$2.3 & 6.7$\pm$3.1 & 4.0$\pm$3.5 & 5.3$\pm$3.1 & \textbf{12.0$\pm$6.0}\\
Single-Hand Hanoi & 8.0$\pm$3.5 & 7.3$\pm$2.3 & 0.7$\pm$1.2 & 14.7$\pm$3.1 & \textbf{16.0$\pm$3.5}\\
Pick Bucket & 74.0$\pm$5.3 & 70.0$\pm$6.9 & 26.7$\pm$3.1 & \textbf{74.7$\pm$11.7} & 60.0$\pm$2.0\\
Microwave /B & 62.7$\pm$3.1 & 56.0$\pm$3.5 & 28.0$\pm$3.5 & \textbf{66.7$\pm$4.2} & \textbf{66.7$\pm$4.6}\\
Unlock iPad /B & 28.0$\pm$3.5 & 25.3$\pm$3.1 & 6.0$\pm$3.5 & 15.3$\pm$4.2 & \textbf{36.0$\pm$10.0}\\
Photograph /B & 2.0$\pm$2.0 & 2.0$\pm$2.0 & 0.0$\pm$0.0 & \textbf{15.3$\pm$5.8} & 12.7$\pm$3.1\\
\midrule
\rowcolor{oursblue}
\textbf{L20 6-task mean} & 30.0$\pm$2.4 & 27.9$\pm$0.5 & 10.9$\pm$1.3 & 32.0$\pm$0.9 & \textbf{33.9$\pm$1.4}\\
\bottomrule
\end{tabularx}
\endgroup
\end{table}

\subsection{Path Complementarity and Privileged Modalities}
\label{sec:ablations}

Table~\ref{tab:main_objectives} isolates the two paths and privileged modalities across all 11 DexJoCo rand-obj tasks (panel A) and both VTLA-Bench LinkerHand O6 tasks (panel B; see Appendix~\ref{app:eval} for uncertainty and Appendices~\ref{app:completed_results} and~\ref{app:o6_dev_metric} for full per-task metrics). Align Only enables Path~1, while Flow Only jointly enables privileged flow regularization ($\lambda_{\rm priv}=0.1$) and residual distillation ($\lambda_{\rm res}=1.0$) in Path~2.

\paragraph{Complementarity across manipulation regimes.}
Both isolated paths improve over Base (52.0\%), with Align Only reaching 55.6\% and Flow Only reaching 57.5\%, while joint training lifts the mean to 62.6\% and outperforms both single paths on 10 of 11 tasks (tying Flow Only on Click Mouse). The two paths help in different regimes rather than duplicating each other.

The clearest interaction appears on Photograph~/B, where viewpoints and camera geometry shift sharply across the grasp. Flow Only degrades below Base (48.0\% vs.\ 60.0\%), whereas pairing the same flow objective with Path~1 alignment turns that drop into 66.7\%. Because the Action Expert is masked from reading the future queries, this reversal is consistent with anticipation shaping the causal VLM features that condition both the base velocity and the residual adapter.

On contact-rich articulated tasks such as Microwave~/B and Pinch Tongs, privileged flow distillation carries the main single-path gain by sharpening post-grasp actuation, while both paths aid Fold Glasses. Joint training preserves these contact-precision gains and surpasses either path alone across all three tasks.

\paragraph{Multimodal privileged context.}
With alignment off, neither modality alone moves far from Base (52.0\%): Physical Only reaches 52.1\% (+0.1 pp) and Visual Only 52.6\% (+0.6 pp). Combining physical state and adapted visual latents yields 57.5\% (+5.5 pp), outperforming both on 7 of 11 tasks (and tying Visual Only on Pick Bucket). Physical Only leads Visual Only on Pinch Tongs and Microwave~/B, but Visual Only leads on Photograph~/B (52.0\% vs.\ 27.3\%). Even multimodal Flow Only trails Base there: enriching the privileged target alone does not reproduce the gain from shaping the causal features that predict it.

\begin{table}[!t]
\centering
\caption{Ablation of decoupled supervision paths and privileged future modalities across DexJoCo rand-obj (A) and VTLA-Bench LinkerHand O6 (B) (O6 evaluation details in Appendix~\ref{app:o6}).}
\label{tab:main_objectives}
\begingroup\footnotesize\setlength{\tabcolsep}{2.5pt}
\begin{tabularx}{\textwidth}{lYYYYYY}
\toprule
 & & \multicolumn{2}{c}{Path Ablation} & \multicolumn{2}{c}{Privileged Modality (Flow Only)} & \\
\cmidrule(lr){3-4}\cmidrule(lr){5-6}
Task & Base & Align Only & Flow Only & Physical Only & Visual Only & DexPrism\\
\midrule
\multicolumn{7}{@{}l}{\textit{(A) DexJoCo rand-obj}}\\
Hammer Nail & 80.7$\pm$7.6 & 76.0$\pm$3.5 & 82.0$\pm$3.5 & 80.0$\pm$5.3 & 70.0$\pm$6.9 & \textbf{84.7$\pm$4.2}\\
Pinch Tongs & 18.7$\pm$5.0 & 29.3$\pm$9.0 & 35.3$\pm$3.1 & \textbf{38.0$\pm$5.3} & 22.7$\pm$8.3 & \textbf{38.0$\pm$5.3}\\
Pick Bucket & 86.7$\pm$3.1 & 85.3$\pm$1.2 & 87.3$\pm$4.2 & 78.7$\pm$7.0 & 87.3$\pm$3.1 & \textbf{92.0$\pm$5.3}\\
Click Mouse & \textbf{74.7$\pm$3.1} & \textbf{74.7$\pm$12.7} & 73.3$\pm$3.1 & 66.0$\pm$4.0 & 69.3$\pm$3.1 & 73.3$\pm$1.2\\
Fold Glasses & 66.0$\pm$2.0 & 79.3$\pm$4.6 & 78.0$\pm$11.1 & 72.7$\pm$8.1 & 75.3$\pm$11.5 & \textbf{80.7$\pm$10.3}\\
Water Plant & 84.0$\pm$5.3 & 86.0$\pm$8.0 & 91.3$\pm$4.2 & 90.0$\pm$2.0 & 86.0$\pm$8.0 & \textbf{92.0$\pm$2.0}\\
Assembly /B & 1.3$\pm$1.2 & 7.3$\pm$3.1 & 4.7$\pm$1.2 & 4.7$\pm$1.2 & 5.3$\pm$1.2 & \textbf{8.0$\pm$2.0}\\
Unlock iPad /B & 28.0$\pm$7.2 & 31.3$\pm$11.0 & 29.3$\pm$2.3 & 23.3$\pm$3.1 & 28.0$\pm$2.0 & \textbf{37.3$\pm$3.1}\\
Hanoi /B & 17.3$\pm$6.4 & 24.7$\pm$10.3 & 22.0$\pm$4.0 & 20.7$\pm$4.2 & 18.7$\pm$4.2 & \textbf{32.0$\pm$4.0}\\
Microwave /B & 54.7$\pm$4.2 & 56.7$\pm$4.2 & 80.7$\pm$6.4 & 72.0$\pm$3.5 & 64.0$\pm$8.0 & \textbf{84.0$\pm$5.3}\\
Photograph /B & 60.0$\pm$9.2 & 60.7$\pm$1.2 & 48.0$\pm$2.0 & 27.3$\pm$9.2 & 52.0$\pm$9.2 & \textbf{66.7$\pm$5.0}\\
\rowcolor{oursblue}
\textbf{11-task mean} & 52.0$\pm$0.7 & 55.6$\pm$2.2 & 57.5$\pm$1.5 & 52.1$\pm$1.6 & 52.6$\pm$2.0 & \textbf{62.6$\pm$1.5}\\
\midrule
\multicolumn{7}{@{}l}{\textit{(B) VTLA-Bench (LinkerHand O6)}}\\
Ball-to-Box Placement & 72.5$\pm$7.1 & 75.0$\pm$6.9 & \textbf{87.5$\pm$5.3} & 82.5$\pm$6.1 & 77.5$\pm$6.7 & \textbf{87.5$\pm$5.3}\\
Soft Paper-Cup Stacking /B & --- & 91.7$\pm$10.5 & 82.7$\pm$30.1 & 92.6$\pm$7.8 & 83.6$\pm$27.2 & \textbf{94.6$\pm$1.4}\\
\bottomrule
\end{tabularx}
\endgroup
\end{table}

\subsection{Qualitative Rollouts and Failure-Mode Resolution}
\label{sec:qualitative_body}

\begin{figure}[!htbp]
    \centering
    \includegraphics[width=0.95\textwidth]{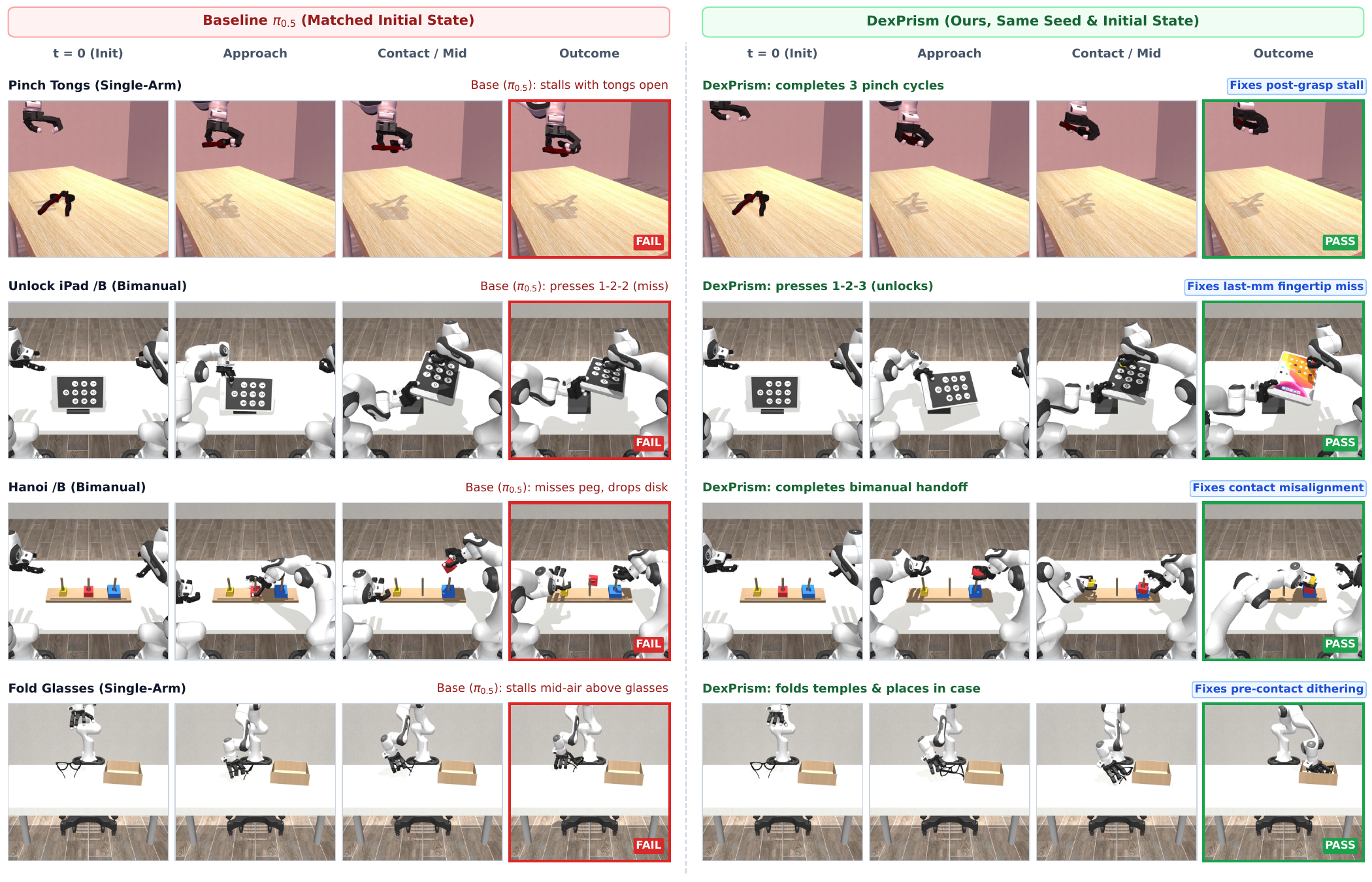}
    \caption{Matched-initialization closed-loop rollouts comparing baseline $\pi_{0.5}$ (left four frames) and DexPrism (right four frames) across four stages ($t=0$, Approach, Contact/Mid, Outcome) from identical initial states (same seed and episode index). Blue pills link each case to the resolved failure mode: post-grasp stall (Pinch Tongs), last-millimeter fingertip miss (Unlock iPad~/B), contact misalignment (Hanoi~/B), and pre-contact dithering/undershoot (Fold Glasses).}
    \label{fig:qualitative}
\end{figure}

Figure~\ref{fig:qualitative} compares matched-initialization rollouts of $\pi_{0.5}$ and DexPrism across four tasks, each isolating a dominant failure mode from our six-mode taxonomy (Appendix~\ref{app:failure_taxonomy}): post-grasp stall on Pinch Tongs (stalling open vs.\ three open--close cycles), last-millimeter fingertip miss on Unlock iPad~/B (\texttt{1--2--2} vs.\ \texttt{1--2--3}), contact misalignment on Hanoi~/B (missing the right peg vs.\ completing the handoff), and pre-contact dithering on Fold Glasses (mid-air stall vs.\ folding and casing). In each case, divergence begins before contact, where future-aware causal features and flow corrections steer the hand into recoverable geometry.

\begin{figure}[!htbp]
    \centering
    \includegraphics[width=0.95\textwidth]{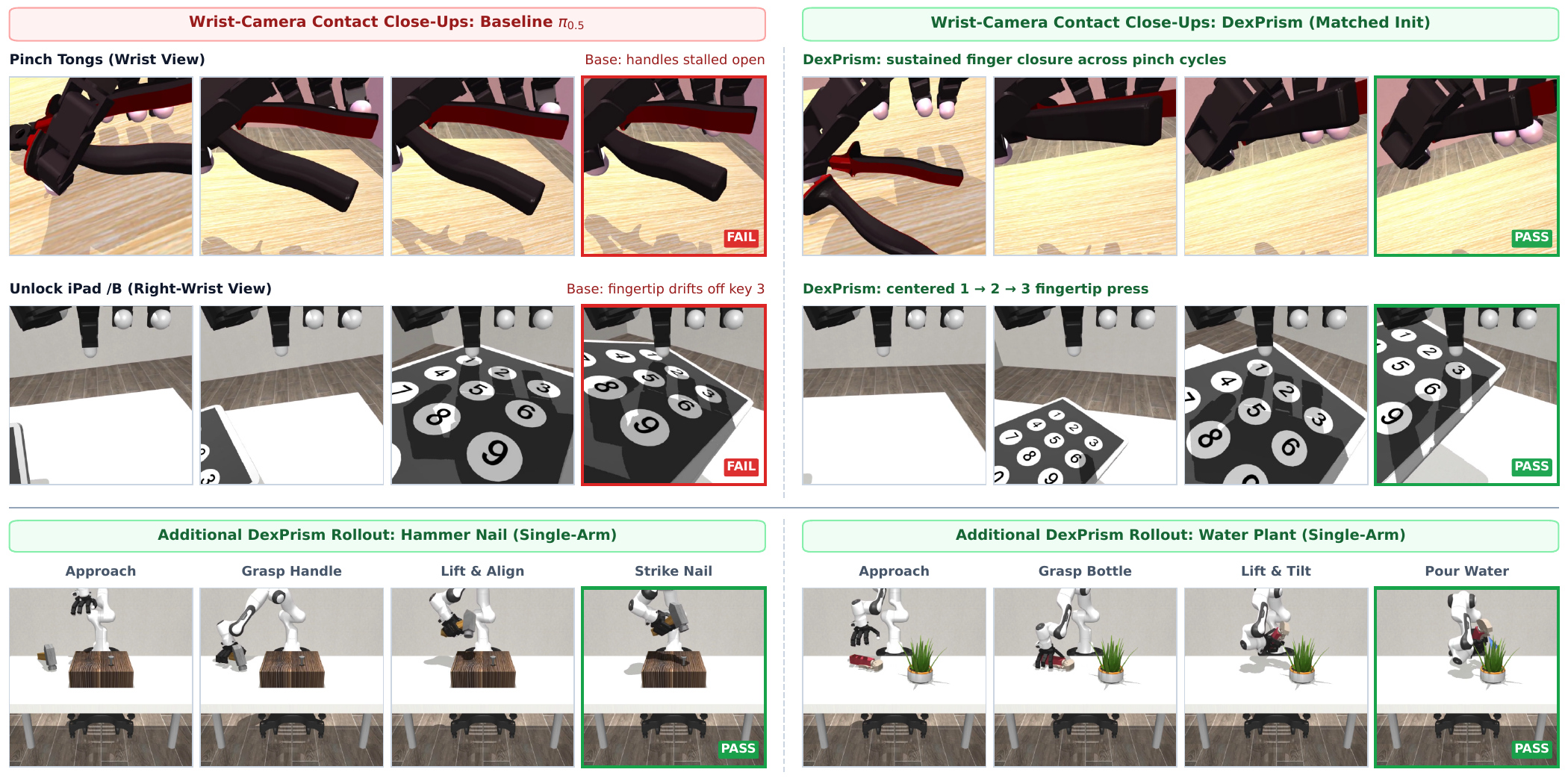}
    \caption{Wrist-camera contact close-ups and additional single-arm rollouts. Top and middle rows: synchronized wrist views from the matched-initialization Pinch Tongs and Unlock iPad~/B episodes, showing sustained finger closure and centered fingertip-to-key alignment under DexPrism compared with baseline $\pi_{0.5}$. Bottom row: four-stage DexPrism rollouts on Hammer Nail (left) and Water Plant (right).}
    \label{fig:qualitative_extra}
\end{figure}

Figure~\ref{fig:qualitative_extra} shows synchronized wrist-camera contact views and two additional DexPrism rollouts. Baseline $\pi_{0.5}$ leaves the Pinch Tongs handles open and drifts off key~\texttt{3} on Unlock iPad~/B, whereas DexPrism sustains finger closure and centered alignment through \texttt{1--2--3}, while also completing multi-phase tool use on Hammer Nail and Water Plant.

\section{Limitations and Conclusion}
\label{sec:conclusion}

\paragraph{Scope and limitations.}
Our validation spans three dexterous hands and two physics engines (MuJoCo and IsaacSim) across rigid and deformable tasks, leaving physical robot deployment as the next step; because DexPrism keeps the exact $\pi_{0.5}$ RGB--proprioception interface with no inference-time future generation, real-time deployment requires no architectural changes. Training also relies on offline future-latent precomputation, simulator privileged states, and a fixed $0.5\text{ s}$ lookahead; replacing simulator states with offline pose trackers, adapting the horizon to contact phase, and separating privileged-flow regularization ($\lambda_{\rm priv}$) from residual distillation ($\lambda_{\rm res}$) are clear directions for follow-up work.

\paragraph{Conclusion.}
DexPrism uses predicted outcomes to shape causal representations and realized outcomes to supervise action velocities. Together, the two paths retain gains on contact-precision tasks and reverse the flow-only regression on Photograph /B. The joint policy outperforms both single paths on 10 of 11 DexJoCo rand-obj tasks, raising mean success from 52.0\% to 62.6\%. Separately trained L20 and O6 policies carry these gains to new hands and a second physics engine under the same deployment interface: RGB, proprioception, and language.

\clearpage
\begingroup\footnotesize\setlength{\bibsep}{2.2pt plus 0.5pt}
\bibliography{references}
\bibliographystyle{\colabbibstyle}
\endgroup

\clearpage

\appendix
\setlength{\LTpre}{5pt}
\setlength{\LTpost}{5pt}
\setlength{\parskip}{3.5pt plus 1pt minus 0.5pt}
\setlength{\textfloatsep}{8pt plus 1.5pt minus 1.5pt}
\setlength{\intextsep}{6pt plus 1.5pt minus 1.5pt}
\renewcommand{\arraystretch}{0.88}
\setlength{\abovecaptionskip}{3pt}
\setlength{\belowcaptionskip}{1pt}
\setlength{\LTcapwidth}{\textwidth}
\raggedbottom
\renewcommand{\theHtable}{supp.\thesection.\arabic{table}}
\renewcommand{\theHfigure}{supp.\thesection.\arabic{figure}}
\counterwithin{table}{section}
\counterwithin{figure}{section}

\section{Implementation and Reproducibility Details}
\label{app:implementation}

\subsection{Compute and Software}
\label{app:compute}

Policy experiments are trained on NVIDIA A100-SXM4-80GB GPUs.
The final policy configuration uses four GPUs per task with FSDP, while Stage-1 visual adaptation and Stage-2 future-latent prediction each run on a single A100 GPU.

\begin{table}[!htbp]
\centering
\caption{Software environment used for policy training and DexJoCo evaluation.}
\label{tab:software}
\begingroup\small\setlength{\tabcolsep}{4pt}
\begin{tabularx}{\textwidth}{lX}
\toprule
Environment & Key Packages and Versions \\
\midrule
Policy training & Python 3.11.15, JAX/jaxlib 0.5.3, Flax (NNX) 0.10.2, PyTorch 2.7.1+cu126, Optax 0.2.4, LeRobot 0.4.0, NumPy 2.4.6, einops 0.8.1, PyAV \\
Closed-loop evaluation & Python 3.11.15, MuJoCo 3.4.0, openpi-client 0.1.0, websockets 17.1, NumPy 1.26.4 \\
\bottomrule
\end{tabularx}
\endgroup
\end{table}

On four A100 GPUs, a 30K-step single-arm run takes about 9 hours (26 hours on one GPU), a 30K-step bimanual run takes about 10 hours, and the final 60K-step multi-view bimanual run takes about 22.3 hours.
Stage-1 visual adaptation takes about 2 hours on one GPU, and Stage-2 future-latent prediction takes about 1.3 hours per camera view on one GPU.

\subsection{Policy Optimization}
\label{app:policy_opt}

We use the official DexJoCo OpenPI $\pi_{0.5}$ initialization and LoRA~\citep{hu2022lora} variants, with a Gemma-2B VLM LoRA and a Gemma-300M Action-Expert LoRA. Only the LoRA parameters and newly added modules (residual adapter, future-query tokens, alignment head, and privileged future-context projections) are trainable, while all remaining pretrained weights stay frozen.
Our recipe matches the official DexJoCo fine-tuning configuration: batch size 32, identical LoRA structure, 30K updates for single-arm tasks and 60K updates for bimanual tasks, and the same public 100-episode demonstration set per task.
The optimizer is AdamW with gradient clipping at 1.0 and a 1K-step linear warmup to $5\times10^{-5}$, followed by a constant learning rate without parameter Exponential Moving Average (EMA).
The action-chunk horizon is $H=30$ at 30 fps.

For the full method, $\lambda_{\rm res}=1.0$, $\lambda_{\rm align}=0.1$, and $\lambda_{\rm priv}=0.1$.
The alignment term is linearly warmed up over the first 1K policy updates.
During policy training, the Action Expert and causal observation tokens are masked from attending to the $N_q=64$ future-query positions.
The physical future context is projected to 4 tokens, and the visual future context is pooled to 64 tokens before projection.

\Needspace{12\baselineskip}
\subsection{DexJoCo Interfaces and Privileged State}
\label{app:interfaces}

Under the canonical DexJoCo policy interfaces, single-arm tasks use 2 RGB views, a 23-D robot state, and a 22-D policy action chunk of horizon $H=30$ (with Click Mouse using an \texttt{ego\_right} third-person view in place of \texttt{front}), while bimanual tasks use 3 RGB views, a 46-D robot state, and a 44-D policy action chunk of horizon $H=30$.

The physical future context is the task-relevant simulator object state (object pose and articulated joint state) read at a future offset of $\Delta=15$ simulator frames (0.5 s at 30 fps), with shorter trajectories clamped at the final frame.
The privileged state contains no velocity, contact-force, or object-velocity signals.
Each privileged vector uses a uniform 32-D format where task-specific state variables occupy fixed semantic slots and unused dimensions are zero-padded. The vector is normalized with a z-score whose per-dimension standard deviation is floored by a data-driven bound, $\max(\mathrm{std},\ \mathrm{range}/4,\ 10^{-2})$, so that static dimensions are not amplified.
The normalized vector is passed through LayerNorm and a linear projection to 4 VLM tokens with learned positional embeddings, which are appended to the privileged forward pass only.
Table~\ref{tab:priv_state} lists the per-task privileged object-state content.
These labels are read directly from the simulator during training. For real-world training data, analogous labels could come from offline pose and articulation tracking while remaining unused at deployment.
For each view $v$, the recorded future visual latent from $E_{\rm dex}$ is pooled to the compact $8\times8$ layout. The $V$ view-specific latents are concatenated and projected into the VLM token space as 64 visual tokens, which are combined with the physical future context.

\begin{table}[!htbp]
\centering
\caption{Per-task privileged object-state content. All tasks use the uniform 32-D vector projected to 4 physical tokens.}
\label{tab:priv_state}
\begingroup\small\setlength{\tabcolsep}{4pt}
\begin{tabularx}{\textwidth}{lX}
\toprule
Task & Privileged object state \\
\midrule
Hammer Nail & hammer (tool) pose and nail state \\
Pinch Tongs & tongs pose \\
Water Plant & spray-bottle pose, plant pose, table height \\
Click Mouse & mouse pose, table height \\
Fold Glasses & glasses pose, case pose, table height \\
Pick Bucket & bucket pose, boxed-object pose, table height \\
Assembly /B & socket pose, peg pose \\
Unlock iPad /B & tablet pose \\
Hanoi /B & tower-base pose \\
Microwave /B & microwave pose and door articulation state \\
Photograph /B & camera pose \\
\bottomrule
\end{tabularx}
\endgroup
\end{table}

\subsection{Stage 1: V-JEPA 2 Visual Adaptation}
\label{app:stage1}

Stage 1 starts from the official V-JEPA 2.1 ViT-g encoder (\texttt{vjepa2\_1\_vitg\_384}, 384$\times$384 input resolution)~\citep{assran2025vjepa2} and adapts it to dexterous trajectories with LoRA.
LoRA rank and alpha are both 16 and are applied to the qkv, projection, and feed-forward layers, giving 19.0M trainable parameters.
Training uses Eq.~\eqref{eq:adapt}: the adapted representation of the current frame is mapped by a lightweight predictor toward the frozen pretrained representation of the frame at $t+\Delta$ with a cosine loss.
Optimization uses AdamW with learning rate $10^{-4}$, zero weight decay, batch size 12, and two epochs.
Frames are sampled with stride 3 and the future target uses $\Delta=15$ frames.
The split uses the first 80\% of episodes for adaptation and the remaining 20\% for validation.
After adaptation, the view-specific predictors are discarded and the adapted encoders are frozen as $\{E_{\rm dex}^{v}\}_{v=1}^{V}$. Each view-specific encoder is shared across all tasks that use the corresponding camera view.

\subsection{Stage 2: Action-Conditioned Future-Latent Prediction}
\label{app:stage2}

Stage 2 fine-tunes a shared V-JEPA 2-AC predictor~\citep{assran2025vjepa2} on top of the frozen $\{E_{\rm dex}^{v}\}_{v=1}^{V}$ for 20 epochs. This predictor learns to anticipate how the demonstrated actions will transform the current visual state into future configurations.
The predictor uses 24 layers, hidden width 1024, 16 attention heads, frame-causal attention, and rotary positional embeddings.
Visual context contains eight frames sampled from 30 fps trajectories with stride 8, yielding an effective rate of approximately 3.75 fps.
Training uses AdamW with learning rate $10^{-4}$, cosine schedule, weight decay 0.04, batch size 8, and equal weighting of the teacher-forcing and two-step autoregressive rollout losses.
The final 10\% of episodes form the validation split.
The action condition is grouped into translation, rotation, and finger-articulation components for single-arm tasks and the corresponding six groups for bimanual tasks. Per-step actions are the mean of the absolute actions over each stride window, normalized per dimension.
Absolute actions are used for conditioning.
For each camera view, the predictor produces a view-specific future latent. The $V$ predicted latents are pooled to $8\times8$, concatenated across views, and projected/resampled to $N_q=64$ target tokens for Eq.~\eqref{eq:align_loss}. The final predicted future latent $\widehat{\mathbf z}_{t+\Delta}^{\rm AC}$ is detached when used as the target.

\subsection{Gradient Routing and Deployment}
\label{app:routing}

For the path ablation in Table~\ref{tab:main_objectives}, the four configurations differ only in the foresight objectives used during training. The Base policy sets $\lambda_{\rm res}=\lambda_{\rm align}=\lambda_{\rm priv}=0$. Alignment Only uses $\lambda_{\rm align}=0.1$ and $\lambda_{\rm res}=\lambda_{\rm priv}=0$. Flow Path Only uses $\lambda_{\rm res}=1.0$, $\lambda_{\rm priv}=0.1$, and $\lambda_{\rm align}=0$. Full DexPrism uses $\lambda_{\rm res}=1.0$, $\lambda_{\rm align}=0.1$, and $\lambda_{\rm priv}=0.1$. For the privileged future-context ablation in Table~\ref{tab:main_objectives}, we fix $\lambda_{\rm align}=0$, $\lambda_{\rm res}=1.0$, and $\lambda_{\rm priv}=0.1$, and vary only the physical and visual components of the privileged future context.
The residual adapter receives the base-path action representation, noisy action, and flow-time embedding, with a zero-initialized output projection so training starts from the exact base policy.
Both the privileged flow residual $\mathbf r_{\rm flow}$ and the adapter's input features ($\mathbf h_{\rm act}$ and $\mathbf e_\tau$) are detached, so $\mathcal L_{\rm res}$ updates only the adapter.
The privileged flow-matching regularizer ($\lambda_{\rm priv}=0.1$) keeps the privileged forward pass a valid velocity field without letting privileged information dominate the shared weights.
The alignment objective updates the future-query embeddings, the alignment head, and the VLM parameters that produce the query representations, while the action-conditioned target stays detached.
The Stage-1 and Stage-2 visual modules are trained before policy optimization and never receive policy gradients.

The DexJoCo inference graph omits the 64 future queries, alignment head, adapted visual encoder, action-conditioned predictor, and privileged pass with its 4 physical and 64 visual tokens. The only additional parameters are those of $f_\phi^{\rm res}$, shared across all $N_{\rm Euler}=10$ Euler steps and applied once per step.

\subsection{Evaluation Details}
\label{app:eval}

The primary evaluation uses DexJoCo rand-obj, which randomizes object placement and table height.
The rand-full rows additionally randomize the full scene configuration, and the multi-task setting evaluates the jointly trained policy on each task under the same protocol.
The rand-full and multi-task baseline statistics are cited from DexJoCo. For the rand-obj policies, we evaluate 50 episodes per seed across evaluation seeds and report mean $\pm$ sample standard deviation (reproduced Base per-seed repeats are listed in Appendix~\ref{app:completed_results}).
Evaluation follows the standard asynchronous OpenPI execution protocol with concurrent chunk generation and 10 Euler integration steps.
\section{Failure Taxonomy and Rollout Diagnostics}
\label{app:qualitative}

\subsection{Representative Failure Patterns}
\label{app:failure_taxonomy}

Figure~\ref{fig:qualitative} in Section~\ref{sec:qualitative_body} illustrates four matched-initialization rollout pairs spanning finger-mediated interaction, articulated manipulation, and bimanual coordination. To characterize the failure modes underlying closed-loop rollouts, we inspect unsuccessful evaluation episodes across the 11 DexJoCo tasks via frame-level visual inspection and simulator trajectory diagnostics (with representative rollouts in Figs.~\ref{fig:qualitative}--\ref{fig:qualitative_extra}), grouping recurrent errors into six dominant categories:

\begin{enumerate}\setlength{\itemsep}{1.5pt}\setlength{\parskip}{0pt}
    \item \textbf{Stall (stationary attractor).} The largest mode, observed across five tasks. The arm stalls in a near-stationary state until the horizon, typically \emph{after} a successful grasp, so the failure occurs in the follow-up motion instead of the initial grasp.
    \item \textbf{Last-millimeter button miss.} Visual localization succeeds, but contact precision falls short. The fingertip lands between keys (Unlock iPad /B), or the palm presses instead of the fingertip and fails to actuate the button (Click Mouse).
    \item \textbf{Undershoot.} The required displacement stops short. Glasses are pressed flat on the table without entering the case or with unfolded temples (Fold Glasses), and the peg hovers above the socket without insertion (Assembly /B).
    \item \textbf{Misalignment.} The tool or object pose is offset at contact. The tool lands at an inclined angle beside the target without an effective stroke, or a disk misses its peg.
    \item \textbf{Grasp miss.} The object is never acquired or the task never starts.
    \item \textbf{Overshoot with drop.} A rare divergent mode in which the target object is knocked off the table and leaves the workspace.
\end{enumerate}

\section{DexJoCo Experimental Details}
\label{app:completed_results}

This section reports complete DexJoCo experimental details. Each policy is evaluated over three independent seeds of 50 episodes (150 rollouts per task). Sample standard deviation uses $n-1$ in the denominator, and macro SD averages tasks within each repeat before taking the SD over repeats. Published baselines retain their source statistics.

\begin{table}[!htbp]
\centering
\caption{Published DexJoCo external policy references (11-task mean, \%)~\citep{wang2026dexjoco,chen2026dexforesight}.}
\label{tab:published_references}
\begingroup\small\setlength{\tabcolsep}{4pt}
\begin{tabularx}{\textwidth}{lYY}
\toprule
\textbf{Method} & \textbf{rand-obj} & \textbf{rand-full} \\
\midrule
ACT & 35.5 $\pm$ 2.0 & 22.7 $\pm$ 1.3 \\
GR00T N1.5 & 40.2 $\pm$ 0.3 & 30.5 $\pm$ 1.1 \\
DP-C & 47.6 $\pm$ 2.0 & 28.4 $\pm$ 1.5 \\
DP-T & 50.4 $\pm$ 1.4 & 20.0 $\pm$ 1.4 \\
$\pi_{0.5}$ (published) & 52.5 $\pm$ 1.4 & 34.1 $\pm$ 2.9 \\
DexForesight (Base 49.4) & 60.5 & --- \\
\rowcolor{oursblue}
\textbf{DexPrism (Ours)} & \textbf{62.6 $\pm$ 1.5} & \textbf{39.4 $\pm$ 1.6} \\
\bottomrule
\end{tabularx}
\endgroup
\end{table}

\begin{table}[!htbp]
\centering
\caption{DexJoCo rand-obj evaluation repeats supporting Table~\ref{tab:main}. Differences use percentage-point units.}
\label{tab:reproduction_full}
\begingroup\small\setlength{\tabcolsep}{3pt}
\begin{tabularx}{\textwidth}{lYYYY}
\toprule
Task & $\pi_{0.5}$ repeats & Base ($\pi_{0.5}$) & DexPrism & Diff.\ (pp) \\
\midrule
Water Plant & 82 / 80 / 90 & 84.0 $\pm$ 5.3 & \textbf{92.0 $\pm$ 2.0} & \textbf{+8.0} \\
Fold Glasses & 66 / 68 / 64 & 66.0 $\pm$ 2.0 & \textbf{80.7 $\pm$ 10.3} & \textbf{+14.7} \\
Click Mouse & 78 / 74 / 72 & \textbf{74.7 $\pm$ 3.1} & 73.3 $\pm$ 1.2 & $-$1.4 \\
Pinch Tongs & 14 / 24 / 18 & 18.7 $\pm$ 5.0 & \textbf{38.0 $\pm$ 5.3} & \textbf{+19.3} \\
Pick Bucket & 90 / 86 / 84 & 86.7 $\pm$ 3.1 & \textbf{92.0 $\pm$ 5.3} & \textbf{+5.3} \\
Hammer Nail & 84 / 72 / 86 & 80.7 $\pm$ 7.6 & \textbf{84.7 $\pm$ 4.2} & \textbf{+4.0} \\
Bimanual Assembly & 0 / 2 / 2 & 1.3 $\pm$ 1.2 & \textbf{8.0 $\pm$ 2.0} & \textbf{+6.7} \\
Bimanual Microwave & 58 / 56 / 50 & 54.7 $\pm$ 4.2 & \textbf{84.0 $\pm$ 5.3} & \textbf{+29.3} \\
Bimanual Unlock iPad & 26 / 36 / 22 & 28.0 $\pm$ 7.2 & \textbf{37.3 $\pm$ 3.1} & \textbf{+9.3} \\
Bimanual Hanoi & 20 / 10 / 22 & 17.3 $\pm$ 6.4 & \textbf{32.0 $\pm$ 4.0} & \textbf{+14.7} \\
Bimanual Photograph & 52 / 58 / 70 & 60.0 $\pm$ 9.2 & \textbf{66.7 $\pm$ 5.0} & \textbf{+6.7} \\
\midrule
\rowcolor{oursblue}
\textbf{11-task average} & 51.8 / 51.5 / 52.7 & 52.0 $\pm$ 0.7 & \textbf{62.6 $\pm$ 1.5} & \textbf{+10.6} \\
\bottomrule
\end{tabularx}
\endgroup
\end{table}

\subsection{Alternative Future-Supervision Implementations}

Both PFD~\citep{fang2026pfd} and FLARE~\citep{zheng2025flare} are implemented on the same OpenPI $\pi_{0.5}$ backbone for the controlled six-task DexJoCoX LinkerHand L20 comparison in Table~\ref{tab:dexjoco_baselines_body}, sharing the exact L20 optimization budget and data pipeline in Appendix~\ref{app:linker_details} (50 demonstrations per task, 10,000 fine-tuning updates, VLM/Action-Expert LoRA ranks 16/32, batch size 32, AdamW cosine schedule $10^{-4}\!\to\!10^{-5}$ with EMA 0.99, and the same frozen V-JEPA 2.1 visual targets and 80-D future proprioception). PFD retains paired future-conditioned predictions, residual correction, and corrected-flow and consistency losses without VLM future-query alignment; under this matched 20-DoF L20 recipe, we observed severe closed-loop instability (10.9\% mean, e.g., dropping from 74.0\% to 26.7\% on Pick Bucket), consistent with unaligned high-DoF residual drift when no separate anticipatory representation shaping is applied. FLARE uses interacting future tokens and future-feature alignment inside the Action Expert under the same schedule, reaching 32.0\%.

\FloatBarrier

\section{DexJoCoX LinkerHand L20 Experimental Details}
\label{app:linker_details}
\label{app:new_settings}
\label{app:l20_cross_embodiment}

\paragraph{Purpose and dataset.}
We test cross-embodiment transfer by training task-specific policies for LinkerHand L20. Each task uses the official 50 DexJoCoX demonstrations per hand--task pair (300 trajectories, 137,746 frames). Current front and wrist RGB views, robot state, instruction, action masks, normalization, sampled batches, and noise are shared within each controlled comparison. Geometric augmentation is disabled. All reported results evaluate three seeds with 50 trials per seed (150 rollouts per task) under the standard DexJoCoX evaluation protocol.

\paragraph{Teacher and physical context.}
The frozen V-JEPA 2.1 current/future-pair encoder supplies an $8\times8$ grid of 1408-dimensional features. The recorded visual target is used for alignment and privileged visual conditioning. Future physical context is an 80-dimensional normalized proprioceptive state at a 0.5-second offset, projected to four tokens; unlike the simulator object state used in DexJoCo, this context relies solely on robot proprioception.

\paragraph{Optimization and deployment.}
VLM and Action Expert LoRA ranks are 16 and 32 with $\alpha/\mathrm{rank}=1$. Action projections, time embeddings, and task-specific heads are trained alongside the LoRA adapters while the remaining pretrained weights remain frozen. AdamW uses $\beta=(0.9,0.95)$, $\epsilon=10^{-8}$, weight decay $10^{-10}$, gradient clipping at 1.0, and effective batch size 32. Learning rate warms up to $10^{-4}$ and cosine-decays to $10^{-5}$, with EMA decay 0.99. At deployment, future context and queries are removed, and policies predict 25-action chunks, execute 8 actions between replanning calls, and use 5 flow integration steps.

\paragraph{Additional L20 control.}
The main matched-protocol comparisons on DexJoCoX LinkerHand L20 appear in Tables~\ref{tab:main}(B) and~\ref{tab:dexjoco_baselines_body}. In addition, an Alignment Only control on the same six tasks achieves a 30.2$\pm$0.5\% mean (Hammer Nail 6.0$\pm$2.0\%, Single-Hand Hanoi 14.7$\pm$2.3\%, Pick Bucket 66.7$\pm$2.3\%, Microwave~/B 64.0$\pm$2.0\%, Unlock iPad~/B 22.0$\pm$2.0\%, Photograph~/B 8.0$\pm$2.0\%), remaining near Base (30.0$\pm$2.4\%) without Path~2 flow correction.
\FloatBarrier

\begingroup\setlength{\LTpre}{2pt}\setlength{\LTpost}{2pt}\renewcommand{\arraystretch}{0.86}\setlength{\textfloatsep}{6pt}\setlength{\intextsep}{4pt}\setlength{\abovecaptionskip}{3pt}\setlength{\belowcaptionskip}{1pt}
\section{VTLA-Bench (AR5-08 + LinkerHand O6) Experimental Details}
\label{app:o6}

\subsection{Single-Arm Ball-to-Box Placement}
\label{app:o6_ball}

\paragraph{Task, embodiment, and data split.}
We test transfer to a new hand and physics engine on the VTLA-Bench (Luban Arena)~\citep{linkerbot2026vtlabench} single-arm ball-to-box placement task in IsaacSim. A 7-DoF AR5-08 right arm with a 6-DoF LinkerHand O6 hand grasps a tabletop tennis ball and places it into an adjacent snack box using 13 active joint-position controls (seven arm joints and six hand joints: thumb CMC pitch/yaw and index, middle, ring, and pinky MCP pitch), driven by overview and right-wrist RGB (Fig.~\ref{fig:o6_cameras}(a)) and measured robot proprioception. The training split comprises 139 episodes from eight demonstration sources, and the held-out evaluation split comprises 40 layouts from two disjoint unseen sources (Source~A and Source~B, 20 layouts per source). All six variants (Base, Align Only, Flow Only, Physical Only, Visual Only, and DexPrism) share the same $\pi_{0.5}$ initialization, matched fine-tuning schedule, frozen V-JEPA 2.1 current/future-pair visual targets at a 0.5 s offset, and future ball/box privileged state.

\begin{figure}[!htbp]
\centering\includegraphics[width=0.76\linewidth]{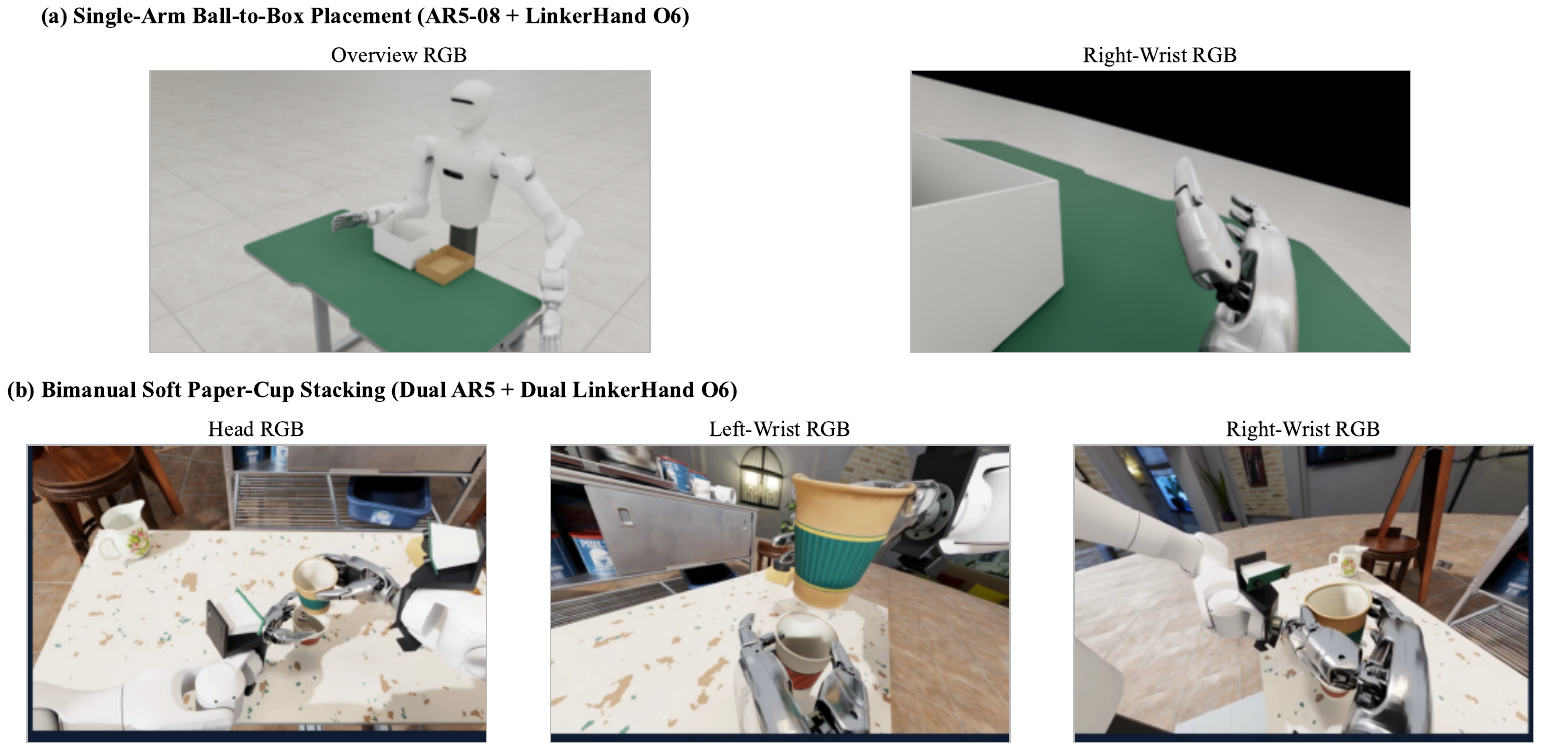}
\vspace{-2pt}
\caption{Camera observations in the VTLA-Bench LinkerHand O6 IsaacSim environments: (a) single-arm ball-to-box placement (overview and right-wrist RGB) and (b) bimanual soft paper-cup stacking (head, left-wrist, and right-wrist RGB).}
\label{fig:o6_cameras}
\end{figure}

\paragraph{Closed-loop evaluation and diagnostics.}
Physics runs at 240 Hz and control at 30 Hz (120 s horizon, executing each 30-action chunk before replanning). An episode succeeds when the 65 mm ball's horizontal footprint lies within the target cavity, its center is at or below the box rim, and its bottom rests on the cavity floor within a 2 mm tolerance (permitting natural protrusion above the 47 mm cavity depth); open-loop demonstration replay succeeds on 39/40 layouts, and all 40 layouts are retained in the denominator.

Table~\ref{tab:o6_ball_ckpts} reports the source-disjoint held-out breakdown across Source~A and Source~B (20 layouts per source), with uncertainty in Tables~\ref{tab:main}(C) and~\ref{tab:main_objectives}(B) given as the Bernoulli standard error over the 40 layouts, and Figure~\ref{fig:o6_results} pairs the closed-loop learning curves with final placement-error diagnostics. Flow Only and DexPrism both raise closed-loop accuracy from 72.5\% (29/40) to 87.5\% (35/40), with most of the margin on the harder Source~B (16/20 for DexPrism and 17/20 for Flow Only vs.\ 11/20 for Base), while the single-modality ablations reach 82.5\% (33/40, Physical Only) and 77.5\% (31/40, Visual Only; Table~\ref{tab:main_objectives}(B)). As shown in Fig.~\ref{fig:o6_results}(b), successful placements all settle inside the cavity ($\le 7.4$ cm), whereas causal Base failures are far outside-cavity misses (21.0--25.7 cm) and Alignment Only pulls misses closer to the rim (14.6--17.5 cm) without consistently clearing it; adding Path~2 resolves this near-rim stall, rescuing 10 layouts that Base misses while regressing on 4.

\begin{table}[!htbp]
\centering
\caption{VTLA-Bench single-arm ball-to-box placement across the 40 source-disjoint held-out layouts (successes/40 and \%), with Source~A / Source~B breakdown (20 layouts per source). Single-modality ablations (Physical Only 33/40, Visual Only 31/40) are reported in Table~\ref{tab:main_objectives}(B).}
\label{tab:o6_ball_ckpts}
\begingroup\footnotesize\setlength{\tabcolsep}{4pt}\renewcommand{\arraystretch}{0.95}
\begin{tabularx}{\textwidth}{lYYYY}
\toprule
Evaluation Slice & Base ($\pi_{0.5}$) & Align Only & Flow Only & DexPrism\\
\midrule
Source~A (20 layouts) & 18/20 (90.0\%) & 13/20 (65.0\%) & 18/20 (90.0\%) & \textbf{19/20 (95.0\%)}\\
Source~B (20 layouts) & 11/20 (55.0\%) & \textbf{17/20 (85.0\%)} & \textbf{17/20 (85.0\%)} & 16/20 (80.0\%)\\
\rowcolor{oursblue}
\textbf{Combined (40 layouts)} & 29/40 (72.5\%) & 30/40 (75.0\%) & \textbf{35/40 (87.5\%)} & \textbf{35/40 (87.5\%)}\\
\bottomrule
\end{tabularx}
\endgroup
\end{table}

\begin{figure}[!htbp]
\centering\includegraphics[width=0.64\linewidth]{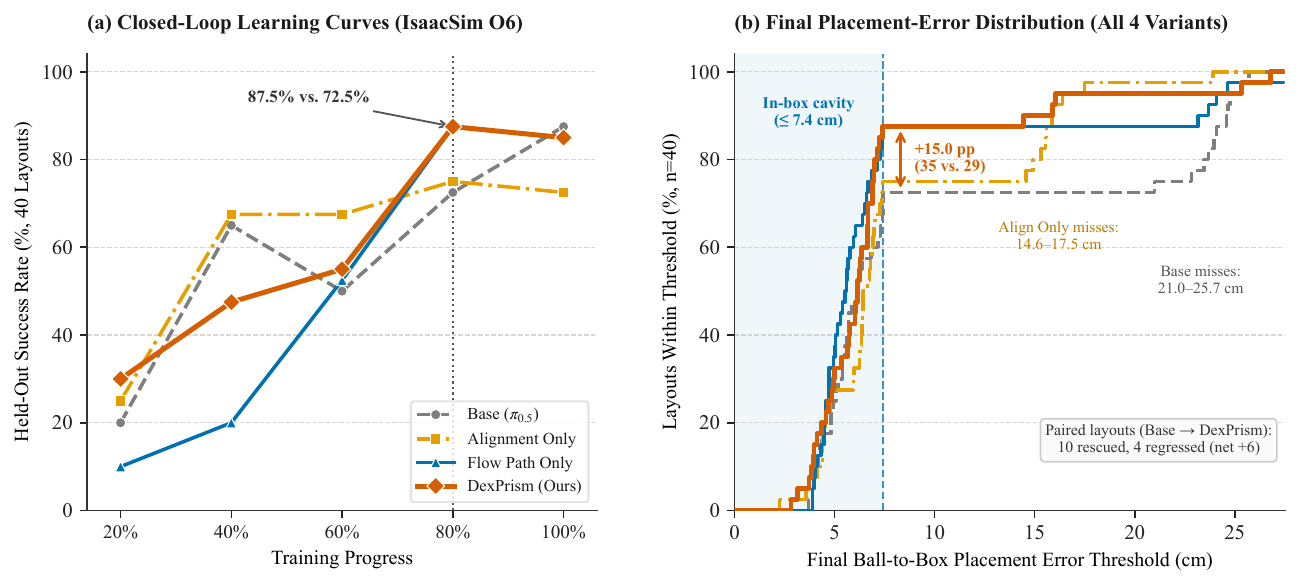}
\vspace{-2pt}
\caption{VTLA-Bench (AR5-08 + LinkerHand O6) closed-loop learning curves over training (a) and cumulative final placement-error distribution across all 40 held-out layouts (b). Path~2 separates inside-cavity placements ($\le 7.4$ cm) from the near-rim and outside-cavity failure regimes.}
\label{fig:o6_results}
\end{figure}

\subsection{Bimanual Soft Paper-Cup Stacking}
\label{app:o6_s6}

\paragraph{Task and evaluation protocol.}
To evaluate deformable-object manipulation under bimanual O6 control, we train five ablation variants (DexPrism, Alignment Only, Flow Only, Physical Context Only, and Visual Context Only) on the VTLA-Bench bimanual soft paper-cup stacking task in IsaacSim. Dual 7-DoF arms with dual 6-DoF LinkerHand O6 hands receive three RGB views (head, left wrist, right wrist; Fig.~\ref{fig:o6_cameras}(b)) and proprioception, and must grasp two deformable paper cups, lift and align them, nest the inner cup inside the outer cup, and release without crushing the cup wall, rim, or base. All five variants are evaluated on the same 10 paired layouts (35 s horizon, 1,000 control steps) under a shared reference-regularized closed-loop controller that localizes both cups from the initial head-camera frame and blends demonstration primitives weighted by each policy's 25-step action predictions (excluding held-out layouts from the reference library). Because the controller and visual localization are identical across variants, performance differences isolate the learned policy predictions.

\begin{figure}[!htbp]
\centering\includegraphics[width=0.86\linewidth]{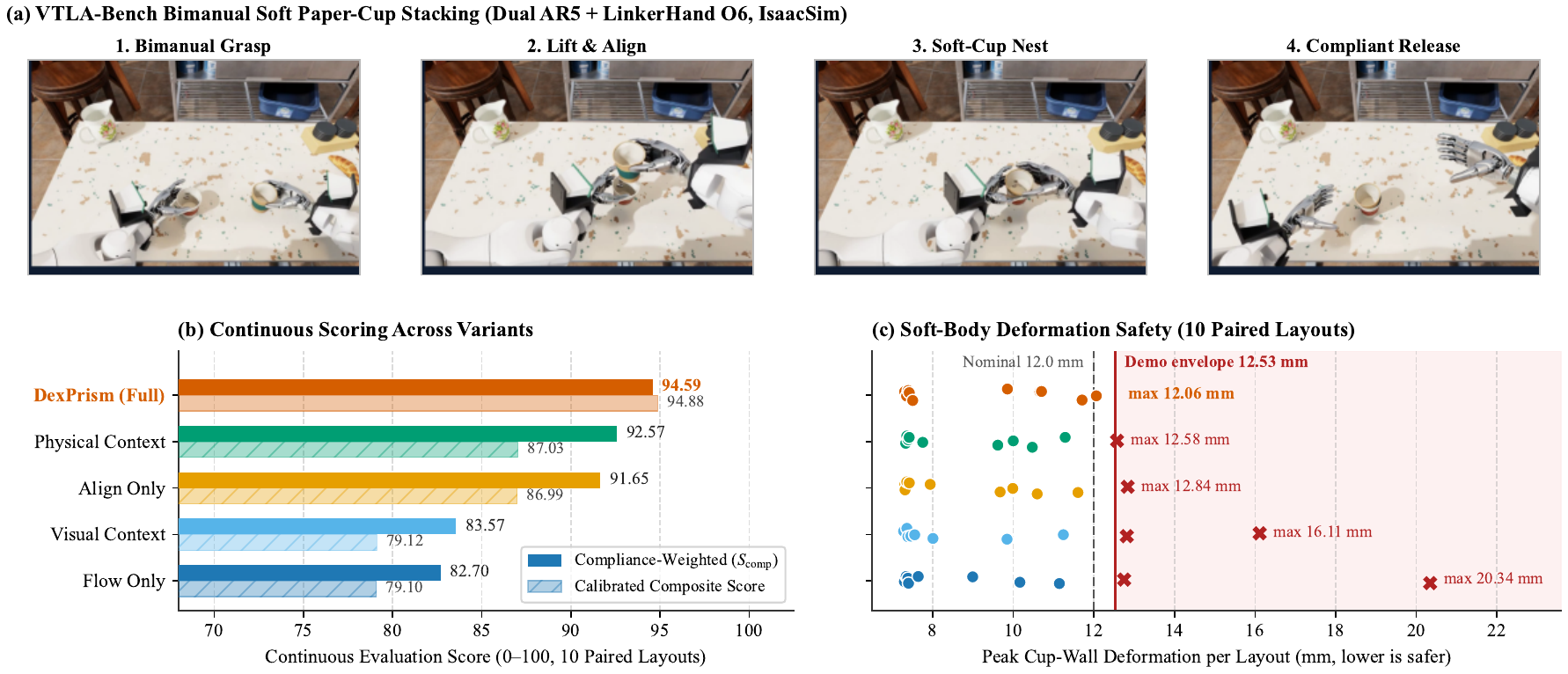}
\vspace{-2pt}
\caption{VTLA-Bench bimanual soft paper-cup stacking with dual AR5 arms and dual LinkerHand O6 hands in IsaacSim: (a) four-stage closed-loop execution from the head camera, (b) compliance-weighted continuous score ($S_{\rm comp}$) across five ablation variants on 10 paired layouts, and (c) peak cup-wall deformation relative to the nominal 12.0 mm limit and empirical 12.53 mm demonstration envelope.}
\label{fig:o6_cup_stacking}
\end{figure}

\subsection{Continuous Compliance-Weighted Evaluation Metric}
\label{app:o6_dev_metric}

The IsaacSim deformable-cup evaluator verifies five sequential task stages (grasp, lift, align, nest, release; stage fraction $P\in[0,1]$) and computes a normalized three-term physical quality index $Q=\frac{1}{3}(q_{\rm wall}+q_{\rm xy}+q_{\rm force})\in[0,1]$ combining peak cup-wall deformation, horizontal nesting alignment error, and peak grip force. Under the standard binary gate, an episode receives $R_0=90+10Q$ when all five stages ($P=1$) and physical limits hold and drops abruptly to a hard floor of $15.0$ upon any violation. On 10 paired layouts, binary pass rates are quantized to 10\% increments and penalize a marginal 0.06 mm deflection identically to a catastrophic 20.34 mm multi-region crush.

Within the VTLA-Bench development evaluation protocol, we therefore pair the demonstration-calibrated composite score (using the empirical demonstration envelope of $12.53$ mm wall deformation and $21.74$ N peak grip force, under which all 50 demonstrations pass) with a continuous compliance-weighted score anchored at the nominal $d_0=12.0$ mm wall limit ($\sigma=2.0$ mm) and gated by stage completion $P$:
\vspace{-4pt}
\begin{equation}
    S_{\rm comp} = P\,(90 + 10Q)\,\exp\!\left(-\frac{\max(0,\, d_{\rm wall}-d_0)}{\sigma}\right).
    \label{eq:s6_scomp}
\end{equation}
\vspace{-4pt}
Because every evaluated rollout under the shared reference-regularized controller completes all five manipulation stages ($P=1$), score differences reflect physical cup-compliance quality rather than incomplete motion. Table~\ref{tab:o6_s6_metrics} and Figure~\ref{fig:o6_cup_stacking}(b--c) summarize all five variants across continuous scores and physical diagnostics. Flow Only and Visual Context Only incur severe multi-region crushes (up to 20.34 mm and 16.11 mm), and Align Only and Physical Context Only exceed the empirical demonstration envelope on the hardest layout. DexPrism maintains worst-case wall deformation at 12.06 mm with 1.12 mm mean nesting accuracy, leading all four ablations on both $S_{\rm comp}$ and calibrated composite score.

\begin{table}[!htbp]
\centering
\caption{VTLA-Bench bimanual soft paper-cup stacking across 10 paired layouts (mean $\pm$ sample SD; lower wall deformation and nesting error are better).}
\label{tab:o6_s6_metrics}
\begingroup\footnotesize\setlength{\tabcolsep}{3.5pt}\renewcommand{\arraystretch}{0.92}
\begin{tabularx}{\textwidth}{lYYYYY}
\toprule
Variant & $S_{\rm comp}$ (0--100) & Calibrated Score & Wall Def.\ (mm) & Max Wall (mm) & Nest XY (mm) \\
\midrule
Flow Only & 82.70$\pm$30.13 & 79.10$\pm$33.79 & 10.05$\pm$4.09 & 20.34 & 1.16$\pm$0.29 \\
Visual Context Only & 83.57$\pm$27.15 & 79.12$\pm$33.80 & 9.51$\pm$3.02 & 16.11 & 1.13$\pm$0.24 \\
Align Only & 91.65$\pm$10.54 & 86.99$\pm$25.30 & 9.21$\pm$2.03 & 12.84 & \textbf{1.09$\pm$0.18} \\
Physical Context Only & 92.57$\pm$7.78 & 87.03$\pm$25.31 & \textbf{9.12$\pm$1.93} & 12.58 & 1.12$\pm$0.20 \\
\rowcolor{oursblue}
\textbf{DexPrism (Full)} & \textbf{94.59$\pm$1.35} & \textbf{94.88$\pm$0.63} & 9.20$\pm$1.99 & \textbf{12.06} & 1.12$\pm$0.21 \\
\bottomrule
\end{tabularx}
\endgroup
\end{table}
\FloatBarrier

\endgroup
\end{document}